\documentclass[conference]{IEEEtran}
\IEEEoverridecommandlockouts
\usepackage{times}

\usepackage{microtype}

\usepackage[numbers]{natbib}
\usepackage{amsmath,amssymb}
\usepackage{booktabs}
\usepackage{graphicx}
\usepackage{multicol}
\usepackage[bookmarks=true]{hyperref}
\hypersetup{
  pdftitle={WeavePace: Multiscale Wavelet Flow for Adaptive Action Pacing in Vision-Language-Action Models},    
  pdfsubject={Phase-adaptive pacing for vision-language-action policies},
  pdfkeywords={vision-language-action policies, action chunking, flow matching, orthonormal wavelet decomposition}
}

\usepackage{xcolor}
\usepackage[table]{xcolor}

\begin{document}
\title{
WeavePace: Multiscale Wavelet Flow for Adaptive Action Pacing in Vision Language Action Models
}
\author{
\IEEEauthorblockN{Weiqi Li\textsuperscript{1}, Dianye Huang\textsuperscript{2*}, Hao Liu\textsuperscript{1}, Mianjie Yu\textsuperscript{3}, Xuantang Xiong\textsuperscript{4}, Guangrun Wang\textsuperscript{1}, and Zhongliang Jiang\textsuperscript{2*}\thanks{\textsuperscript{*}Corresponding authors: Dianye Huang and Zhongliang Jiang.}}
\IEEEauthorblockA{\textsuperscript{1}Sun Yat-sen University\quad
\textsuperscript{2}The University of Hong Kong\quad
\textsuperscript{3}University of Macau\quad
\textsuperscript{4}Tencent\\
{\hypersetup{pdfborder={0 0 0}}\href{https://liwq229.github.io/WeavePace/}{\textcolor{magenta}{https://liwq229.github.io/WeavePace/}}}}
}
\maketitle

\begin{abstract}

Vision-language-action models trained on human demonstrations inevitably inherit human execution timing, creating a \textit{timing gap} between demonstrated trajectories and robot capabilities. Existing methods either decouple timing adaptation from policy learning or restrict every action within a chunk to a fixed time interval, hindering the balance between execution efficiency and interaction precision. We introduce \emph{WeavePace}, a flow-matching VLA framework that jointly predicts robot actions and their individual \textit{pace}, defined as the execution interval between consecutive generated actions. Conditioned on a speed scaling factor, a single policy supports both demonstrated and accelerated execution, speeding up transit phases while preserving or refining temporal resolution during interaction phases without explicit phase classifiers or routers. Because joint action and pace generation entangles broad trajectory progression with fine-grained local adjustments, we integrate a pace-guided multiscale wavelet refinement branch into the pretrained action expert. Decomposing pace and actions into complementary coarse and fine subspaces via Haar wavelets and Alpert multiwavelets, this branch refines the pace estimate first to guide coarse- and fine-scale action corrections at each denoising step. Built upon $\pi_{0.5}$, WeavePace improves both task success and execution efficiency across LIBERO, Planar and 3D Push-T, MuJoCo fluid pouring, and two real-world manipulation tasks.

\end{abstract}

\maketitle

\section{Introduction}
\label{sec:introduction}

\suppressfloats[t]
\begin{figure}[t]
\centering
\includegraphics[width=0.95\columnwidth]{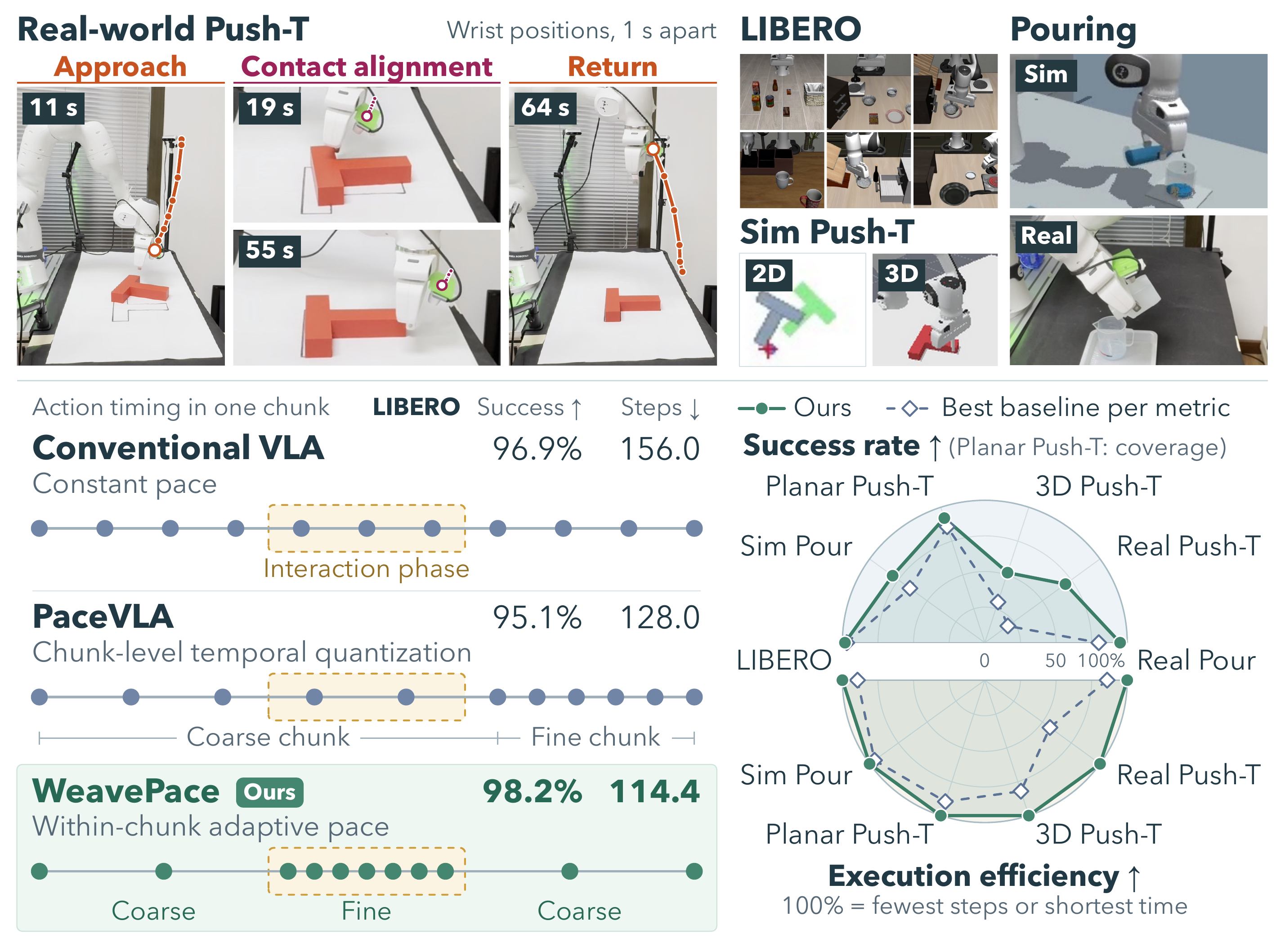}
\caption{
WeavePace adapts pace within a chunk, fine at contact and coarse in free motion, achieving higher success and efficiency across simulation and real-world tasks. \textbf{Bottom left:} constant, chunk-level, and within-chunk pacing, with LIBERO success and steps (Table~\ref{tab:libero}). \textbf{Right:} success and efficiency (100\% = fewest steps or shortest time) versus the best baseline per task.
}
\label{fig:teaser}
\end{figure}

\begin{figure*}[t]
\centering
\includegraphics[width=0.95\textwidth]{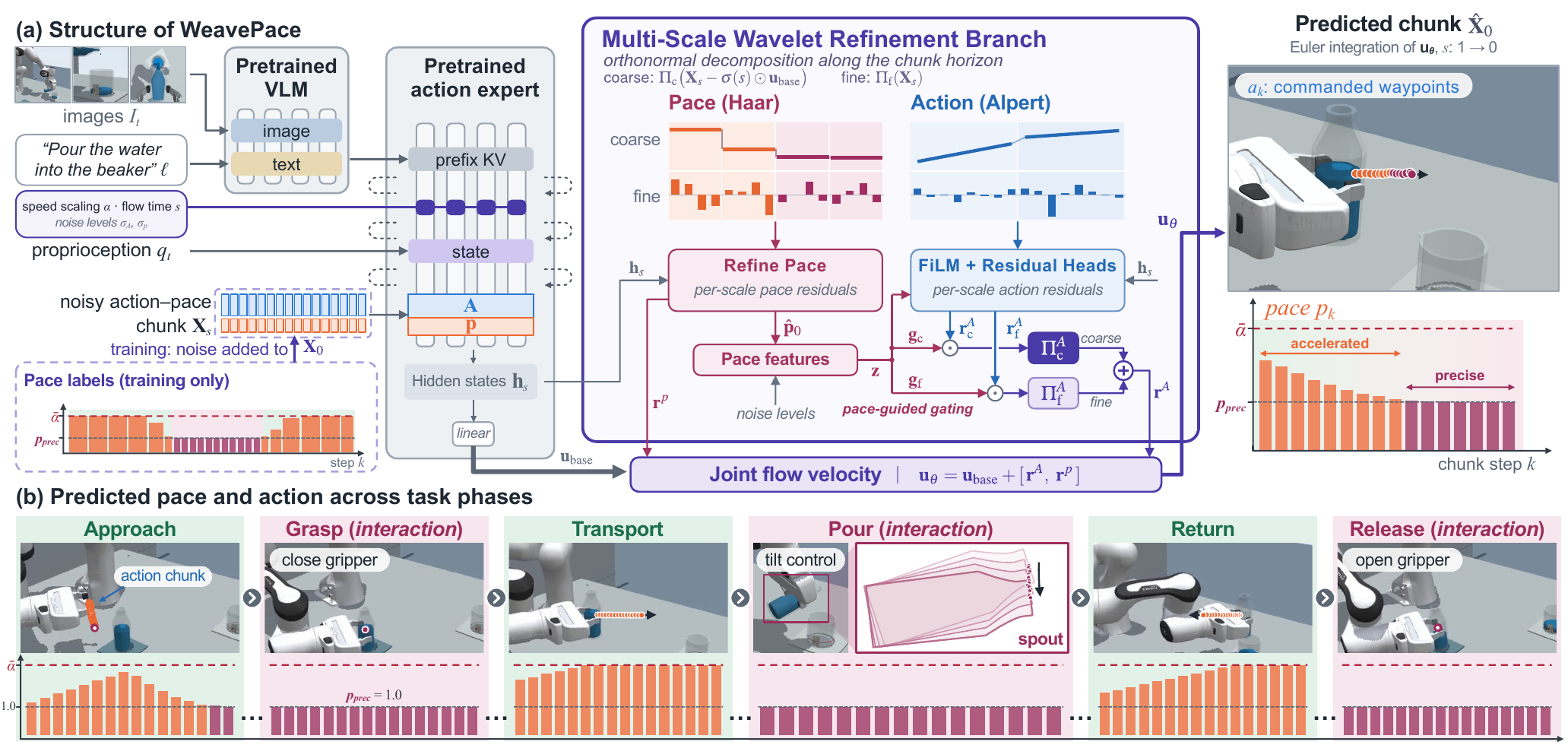}
\caption{Overview of WeavePace. (a) Conditioned on the observation, the speed scaling factor $\alpha$, the flow time, and the noise levels, the pretrained action expert predicts a base velocity $\mathbf u_{\mathrm{base}}$ for the noisy action--pace chunk $\mathbf X_s$. The multi-scale wavelet refinement branch refines the pace first and uses it to gate coarse- and fine-scale action residuals. Pace labels are used only for training. (b) Predicted pace and waypoints in a pouring rollout: the pace rises toward $\bar\alpha$ in transit phases and returns to the precision pace in interaction phases.}
\label{fig:framework}
\end{figure*}

Vision-language-action (VLA) models have become a promising approach to learning language-conditioned manipulation from large-scale demonstrations~\cite{kim2024openvla,intelligence2025pi05}, mapping multimodal inputs to executable action chunks. However, these policies inevitably inherit the human timing embedded in the training data. Specifically, in teleoperation data, human-demonstrated trajectories rarely push the robotic arm to its full velocity limits, leaving the manipulator's speed capabilities underutilized~\cite{moon2026retiming}. Conversely, in egocentric human data, the embodiment gap prevents robots from executing dexterous maneuvers at human speeds~\cite{shirasaka2026robopace}. We refer to this temporal mismatch as the \textit{timing gap}. Bridging this gap requires modeling timing during policy training so that execution speed can be adapted to the robot's capabilities at deployment. In this work, from a robot-centric perspective, we formalize the execution interval between two consecutive generated actions as \textit{pace}, denoted as $p$.

\par
Recent efforts have moved beyond executing action chunks at a constant pace, instead adapting timing to varying task demands. DemoSpeedup~\cite{guo2025demospeedup} accelerates demonstrations offline, whereas SAIL~\cite{ranawaka2025sail} and RoboPace~\cite{shirasaka2026robopace} regulate execution speed online during deployment; both strategies, however, leave timing decoupled from policy learning. To bring temporal adaptation directly into the policy, PaceVLA~\cite{jeon2026pacevla} quantizes time at the chunk level and routes across discrete speed modes. Yet, this paradigm restricts every action within a chunk to a single rate. In practice, manipulation tasks frequently switch between rapid free space transit and delicate contact interactions within a single action horizon. Because an interaction phase can begin or end at any step of a chunk, a single chunk-level rate must either carry a coarse pace into the interaction, under-sampling contact, or extend a fine pace into the surrounding transit, wasting execution time (Fig.~\ref{fig:teaser}, bottom left). Constant-pace chunking avoids this mismatch only by executing every phase at demonstration speed. Operating at such coarse temporal granularity can hinder the policy from balancing execution efficiency and interaction precision.

\par
To address this challenge, we introduce \emph{WeavePace}, a VLA framework that jointly predicts robot actions and their individual paces, weaving the fixed-pace action chunks into temporally adaptive trajectories (Fig.~\ref{fig:teaser}). A larger pace advances farther along the demonstrated motion, while a smaller pace provides finer temporal sampling. We distinguish \emph{interaction phases}, where task outcomes are sensitive to interaction precision or timing, from \emph{transit phases}, where faster progression is permissible. Each demonstration is represented by two temporal parameterizations: a demonstrated trajectory that preserves the original demonstration speed, and an accelerated trajectory that speeds up transit phases up to a prescribed acceleration limit while preserving or reducing pace during interaction phases. Conditioning the policy on a speed scaling factor resolves the ambiguity between these alternative timings of the same task and enables a unified policy for both demonstrated and accelerated execution.

\par
Jointly predicting actions and pace, however, entangles two distinct scales within a single horizon: broad pace shift the overall spatial span of the chunk, whereas abrupt pace transitions demand fine-grained action adjustments. To capture this coupling explicitly, we integrate a \emph{pace-guided multiscale wavelet refinement} branch into the pretrained flow-matching action expert (Fig.~\ref{fig:framework}(a)). This branch decomposes pace and action sequences into complementary coarse and fine temporal subspaces using Haar wavelets and Alpert multiwavelets, respectively. At each denoising step, the refined pace estimate guides both coarse- and fine-scale action corrections, coordinating overall motion progression with local interaction precision. Our main contributions are threefold:
\begin{itemize}
    \item \textbf{Within-chunk temporal adaptation.}
    We formulate pace as a learnable per-action variable and jointly generate actions and paces within a speed-conditioned flow-matching VLA, enabling fine-grained temporal adaptation without explicit phase classifiers or routers.
    \item \textbf{Pace-guided multi-scale wavelet refinement.}
    We introduce an orthonormal wavelet-based residual architecture that explicitly couples temporal progression with multi-scale action generation, facilitating efficient transit and precise interaction within a single action chunk.
    \item \textbf{Comprehensive empirical validation.}
    Built upon $\pi_{0.5}$~\citep{intelligence2025pi05}, WeavePace demonstrates improved task success and execution efficiency across \textit{LIBERO}~\citep{liu2023libero}, \textit{Planar Push-T}~\citep{florence2021ibc,chi2023diffusion}, \textit{3D Push-T}~\citep{tao2025maniskill3}, \textit{MuJoCo fluid pouring}~\citep{todorov2012mujoco}, and two real-world manipulation tasks, supported by systematic ablation studies.
\end{itemize}

\section{Related Work}
\label{sec:related_work}
\noindent\textbf{Action Chunking and Trajectory Representation.}
VLA models such as $\pi_{0.5}$~\citep{intelligence2025pi05} use flow matching~\citep{lipman2023flow} to generate continuous action chunks. When training targets are sampled at a fixed interval, the displacement between successive targets encodes how quickly the demonstrator moved. Other work changes how chunks are planned or executed, mixing several prediction horizons~\citep{jing2025moh}, keeping consecutive chunks consistent under inference delay~\citep{black2025rtc}, or overlapping inference with execution by forecasting the execution-time state~\citep{tang2025vlash}, yet none adapts the interval between consecutive actions within a chunk. An alternative is to change the trajectory representation: Spline Policy~\citep{tian2026spline} supports temporal resampling of a predicted curve, B-spline Policy~\citep{han2026bspline} predicts control points and knots that specify a trajectory segment, and Streaming Flow Policy~\citep{jiang2025sfp} treats the action trajectory itself as the flow trajectory so that actions can be streamed during sampling. WeavePace instead retains the pretrained VLA action representation and augments each chunk with a sequence of pace values.

\par\noindent\textbf{Retiming Demonstrations and Predicted Trajectories.}
Classical movement primitives separate path shape from timing through a phase variable~\citep{ijspeert2013dmp}, and learning-based methods adapt manipulation timing offline or at deployment. During training, DemoSpeedup~\citep{guo2025demospeedup} uses action entropy to identify segments that can be downsampled, AWE~\citep{shi2023awe} approximates demonstrations with sparse waypoints, SkiP~\citep{dai2026skip} relabels redundant segments so that the policy jumps to the next key segment in a single decision, Moon et al.~\citep{moon2026retiming} learn a speed prior from demonstrations to retime trajectories, and RePace~\citep{lee2026repace} compares candidate speedups across successive windows to determine local acceleration. At deployment, timing decisions can also account for the demands of the predicted motion: SAIL~\citep{ranawaka2025sail} adjusts execution speed according to motion complexity, RoboPace~\citep{shirasaka2026robopace} accounts for contact to accelerate free-space transit and slow near interaction, and PTS~\citep{chen2026samepath} rescales time along the predicted path without retraining, subject to actuator limits and inference latency. In contrast, WeavePace embeds timing directly into generation, shaping the generated actions and guiding both coarse and fine action corrections at every denoising step.

\par\noindent\textbf{Learning Pace in Manipulation Policies.}
Policies can also learn how execution speed should vary with the observed scene. TempoVLA~\citep{jing2026tempovla} conditions action generation on a requested speed, while AutoSpeed~\citep{hu2026autospeed} learns stage-dependent speed ratios from candidate chunks spanning different temporal horizons. PaceVLA~\citep{jeon2026pacevla} selects a decoder at each policy query, assigning the resulting chunk a discrete temporal granularity and prediction horizon. PathTime-VLA~\citep{huang2026pathtime} represents timing within the chunk explicitly by factoring motion into a progress-indexed path and an interval-time profile. Instead, WeavePace jointly generates actions and continuous stepwise paces in a flow conditioned on speed, coupling both predictions during denoising so the evolving pace estimate directly guides action sequence refinement.

\par\noindent\textbf{Multiscale Representations for Action Generation.}
Frequency-domain methods exploit temporal structure in action sequences. FAST~\citep{pertsch2025fast} compresses action chunks with the discrete cosine transform for autoregressive tokenization, and FAFM~\citep{guo2026fafm} applies flow matching to discrete cosine coefficients and reconstructs continuous actions by cosine expansion. Wavelet-based policies use lifting schemes~\citep{huang2025wavelet} or multiscale action representations~\citep{yang2025wavelet} to capture both broad motion trends and local detail, while ResVLA~\citep{zhong2026resvla} predicts a low-frequency trajectory prior from vision and language and learns a residual flow to the target actions. In contrast, WeavePace keeps its pretrained action expert in the time domain and adds a residual branch using Haar wavelets for pace and Alpert multiwavelets for actions. At each denoising step, the refined pace guides coarse corrections to chunk span and fine adjustments to local motion as the task enters or leaves an interaction phase.

\section{Method}
\label{sec:method}
WeavePace extends a pretrained flow-matching VLA to predict the pace of every action in a chunk jointly with the action itself, conditioned on a speed scaling factor.
Fig.~\ref{fig:framework} summarizes the overall pipeline.

\subsection{Overview of WeavePace}
\label{sec:method_formulation}
\label{sec:method_allocation}

\noindent\textbf{Formulation.}
At control step $t$, the policy receives an observation $o_t=(\{I_t^{(v)}\}_{v=1}^{V},\ell,q_t)$, consisting of $V$ camera images, a language instruction $\ell$, and the proprioceptive state $q_t$, together with the speed scaling factor $\alpha\in\{1,\bar\alpha\}$, where $\bar\alpha>1$ is a prescribed acceleration limit.
It models $\pi_\theta(\mathbf A,\mathbf p\mid o_t,\alpha)$ with flow matching~\citep{lipman2023flow}, where $\mathbf A=[a_0,\dots,a_{H-1}]^\top\in\mathbb R^{H\times d_a}$ is a chunk of $H$ absolute joint or end-effector action targets of dimension $d_a$, and $\mathbf p=[p_0,\dots,p_{H-1}]^\top\in\mathbb R^{H}$ contains their individual paces: for demonstrations recorded at sampling interval $\Delta t$, each $p_k=\tau_{k+1}-\tau_k$ is the demonstration-time interval (in units of $\Delta t$) spanned by action $a_k$ within one control period, so $p_k>1$ accelerates execution and $p_k<1$ provides denser temporal sampling.
Under $\alpha=1$, every action preserves the demonstration pace ($p_k=1$). Under $\alpha=\bar\alpha$, pace adapts by task phase: transit phases accelerate up to $\bar\alpha$, whereas interaction phases remain at a precision pace $p_{\mathrm{prec}}\le 1$ (e.g., $p_{\mathrm{prec}}=1$ keeps the original step size, while $p_{\mathrm{prec}}=0.5$ doubles temporal resolution).
Both actions and pace are predicted, but only $\mathbf A$ is sent to the robot controller.

\noindent\textbf{Data preparation.}
Given demonstrations recorded at sampling interval $\Delta t$, each demonstration step carries a binary phase label $c\in\{0,1\}$, where $c=1$ marks an interaction phase and $c=0$ marks a transit phase.
The labels are determined by task-specific rules based on gripper events, contact, or task progress, such as block coverage in Push-T (Table~\ref{tab:phase_rules}; Sec.~\ref{sec:experiments}).

\begin{table}[!t]
\centering
\caption{Offline interaction-phase definitions ($c{=}1$) across domains.}
\label{tab:phase_rules}
\footnotesize
\renewcommand{\arraystretch}{1.08}
\setlength{\tabcolsep}{4pt}
\begin{tabular*}{\columnwidth}{@{\extracolsep{\fill}}ll@{}}
\toprule
\textbf{Domain} & \textbf{Interaction phase ($c{=}1$)} \\
\midrule
LIBERO (40 tasks)     & Steps preceding gripper open/close and contact \\
Planar Push-T$^\star$ & Goal block coverage $\ge 0.60$ \\
3D \& Real Push-T     & Block contact and fine alignment \\
Sim \& Real Pour      & Bottle grasping, pouring, and placement \\
\bottomrule
\end{tabular*}

\vspace{3pt}
\parbox{\columnwidth}{\scriptsize $^\star p_{\mathrm{prec}}{=}0.5$ on Planar Push-T; $p_{\mathrm{prec}}{=}1.0$ on all other domains ($\bar\alpha{=}2.5$, $H{=}16$).}
\end{table}
For every demonstration, we construct two temporal parameterizations.
The demonstrated trajectory ($\alpha=1$) preserves the original demonstration speed, with $p_k=1$ for all $k$.
The accelerated trajectory ($\alpha=\bar\alpha$) is obtained by retiming the demonstration such that each step $k$ satisfies
\begin{equation}
p_k \in
\begin{cases}
\{p_{\mathrm{prec}}\}, & c_k=1,\\
[p_{\mathrm{prec}},\bar\alpha], & c_k=0,
\end{cases}
\label{eq:pace_alloc}
\end{equation}
where $c_k$ denotes the phase label of the segment containing step $k$. Hence $\bar\alpha$ bounds the pace only in transit phases; when $p_{\mathrm{prec}}<1$, interaction phases of the accelerated trajectory are sampled more densely than in the demonstrated trajectory.
To prevent any action from straddling a phase or gripper transition, we retime each demonstration segment by segment so that step boundaries align with phase boundaries.
Each segment of consecutive steps sharing one pace cap is split into the fewest equal-pace steps within that cap, leaving no short remainder step.
Within transit segments, the cap rises up to $\bar\alpha$ in open motion and tapers smoothly toward $p_{\mathrm{prec}}$ near interaction boundaries (or obeys a lower local speed limit when needed), whereas interaction segments are sampled uniformly at pace $p_{\mathrm{prec}}$ (subdividing each step when $p_{\mathrm{prec}}<1$).
The action target $a_k$ is obtained by linearly interpolating the demonstrated trajectory at the end timestamp of step $k$.

Before training, each scalar pace is linearly mapped to $[-1,1]$, matching the numerical range of the normalized action channels of $\pi_{0.5}$:
\begin{equation}
\tilde p_k = 2\,\frac{p_k - p_{\min}}{p_{\max} - p_{\min}} - 1,
\label{eq:pace_norm}
\end{equation}
where $p_{\min}=p_{\mathrm{prec}}$ and $p_{\max}=\bar\alpha$ denote the smallest and largest admissible paces of the task.
Each training sample pairs the observation at the start of a chunk and the speed scaling factor $\alpha$ with the clean chunk
\begin{equation}
\mathbf X_0=[\mathbf A_0,\mathbf p_0]\in\mathbb R^{H\times(d_a+1)},\quad
\mathbf A_0=\mathbf A,\ \ \mathbf p_0=\tilde{\mathbf p},
\label{eq:joint_chunk}
\end{equation}
whose $k$-th row $(a_k^\top,\tilde p_k)$ contains the $k$-th action and its normalized pace; the subscripts $0$ and $s$ on $\mathbf X$, $\mathbf A$, and $\mathbf p$ denote the clean chunk and its noisy version at flow time $s$ (Sec.~\ref{sec:method_joint}).
Phase annotations are used only to construct these labels and are not required at test time.

\noindent\textbf{Policy inference.}
At test time, $\alpha=1$ yields demonstrated execution and $\alpha=\bar\alpha$ yields accelerated execution; all experiments use $\alpha=\bar\alpha$.
Given $o_t$ and $\alpha$, the policy samples $\mathbf X_1\sim\mathcal N(\mathbf 0,\mathbf I)$ and integrates the learned velocity field from $s=1$ to $s=0$ with ten Euler steps (Sec.~\ref{sec:method_joint}), producing $\hat{\mathbf X}_0=[\hat{\mathbf A}_0,\hat{\mathbf p}_0]$.
The actions $\hat{\mathbf A}_0$ are executed directly at the robot's native control rate.
Because each predicted action already spans its predicted pace along the demonstration trajectory, neither temporal resampling of the actions nor retuning of the controller gains is required.
The predicted pace $\hat{\mathbf p}_0$ is not sent to the controller; it guides the action refinement during denoising (Sec.~\ref{sec:method_wavelet}).

\subsection{Pace-Action Joint Denoising}
\label{sec:method_joint}
\label{sec:method_cogeneration}

In the denoising stage (Fig.~\ref{fig:framework}(a), left), flow time $s\in[0,1]$ interpolates from noise ($s=1$) to data ($s=0$) using separate noise schedules $\sigma_A(s)$ and $\sigma_p(s)$ for actions and pace, akin to the independent per-token noise levels of Diffusion Forcing~\citep{chen2024diffusionforcing}:
\begin{equation}
\begin{aligned}
\mathbf A_s&=(1-\sigma_A(s))\,\mathbf A_0+\sigma_A(s)\,\boldsymbol\varepsilon^A,\\
\mathbf p_s&=(1-\sigma_p(s))\,\mathbf p_0+\sigma_p(s)\,\boldsymbol\varepsilon^p,
\end{aligned}
\label{eq:joint_flow}
\end{equation}
where $\boldsymbol\varepsilon^A,\boldsymbol\varepsilon^p\sim\mathcal N(\mathbf 0,\mathbf I)$ and $\mathbf X_s=[\mathbf A_s,\mathbf p_s]$.
Actions follow the linear schedule $\sigma_A(s)=s$, whereas pace uses $\sigma_p(s)=(1-\mu)s+\mu s^2$ with $\mu$ ramped from $0$ to $1$ after warmup so both channels align initially.
Once $\mu=1$, $\sigma_p(s)\le\sigma_A(s)$ for all $s$ (e.g., $0.25$ vs.~$0.5$ at $s=0.5$), so pace denoises ahead of actions, giving a cleaner guidance at every step (Sec.~\ref{sec:method_wavelet}).

The action expert takes $q_t$ and the $H$ rows of $\mathbf X_s$ as input tokens and attends to the VLM prefix features.
The flow time $s$, the speed scaling factor $\alpha$, and the noise levels $(\sigma_A(s),\sigma_p(s))$ are embedded and condition every layer of the expert.
The expert outputs per-step hidden states $\mathbf h_s\in\mathbb R^{H\times d_h}$ and a base velocity $\mathbf u_{\mathrm{base}}=[\mathbf u^A_{\mathrm{base}},\mathbf u^p_{\mathrm{base}}]\in\mathbb R^{H\times(d_a+1)}$. 
The final velocity $\mathbf u_\theta$ (Sec.~\ref{sec:method_wavelet}, Eq.~\eqref{eq:joint_velocity}) is trained with the conditional flow-matching loss~\citep{lipman2023flow,black2025pi0}
\begin{equation}
\mathcal L=\mathbb E\,\left\{\big\|\mathbf u_\theta(\mathbf X_s,o_t,\alpha,s)-(\boldsymbol\varepsilon-\mathbf X_0)\big\|^2\right\},
\label{eq:fm_loss}
\end{equation}
where $\boldsymbol\varepsilon=[\boldsymbol\varepsilon^A,\boldsymbol\varepsilon^p]$ and the squared error is averaged uniformly over the $H$ steps and $d_a+1$ channels.
As each channel is affine in its own noise level (Eq.~\eqref{eq:joint_flow}), $\boldsymbol\varepsilon-\mathbf X_0$ is the derivative of $\mathbf X_s$ with respect to that level, so the target scale is unaffected by the nonlinear pace schedule.
Accordingly, each Euler step from $s$ to $s'<s$ updates the two channels as $\mathbf A_{s'}=\mathbf A_s+[\sigma_A(s')-\sigma_A(s)]\,\mathbf u^A_\theta$ and $\mathbf p_{s'}=\mathbf p_s+[\sigma_p(s')-\sigma_p(s)]\,\mathbf u^p_\theta$.

\subsection{Pace-Guided Multi-Scale Wavelet Refinement}
\label{sec:method_wavelet}

Because sustained pace levels govern long-range trajectory progression while local pace transitions require fine-grained action adjustments, the refinement branch (Fig.~\ref{fig:framework}(a), center) decomposes the pace and action sequences into complementary \emph{coarse} and \emph{fine} temporal subspaces to apply pace-guided corrections.

\noindent\textbf{Wavelet decomposition.}
Let $\mathbf W_{\mathrm c}\in\mathbb R^{H_{\mathrm c}\times H}$ ($\mathbf W_{\mathrm c}\mathbf W_{\mathrm c}^\top=\mathbf I$) contain the $H_{\mathrm c}$ scaling (low-frequency) rows of an orthonormal wavelet matrix.
Applied column-wise to any $H$-step sequence $\mathbf Z\in\mathbb R^{H\times m}$, the complementary orthogonal projections onto the coarse and fine temporal subspaces ($\mathbf Z=\Pi_{\mathrm c}(\mathbf Z)+\Pi_{\mathrm f}(\mathbf Z)$) are
\begin{equation}
\Pi_{\mathrm c}(\mathbf Z)=\mathbf W_{\mathrm c}^\top\mathbf W_{\mathrm c}\mathbf Z,\qquad
\Pi_{\mathrm f}(\mathbf Z)=\mathbf Z-\Pi_{\mathrm c}(\mathbf Z).
\label{eq:wavelet_proj}
\end{equation}
Unlike global cosine bases~\citep{pertsch2025fast,guo2026fafm}, whose truncation spreads a pace switch over the whole chunk, compactly supported wavelets confine it to the block containing the switch.
We choose a channel-specific basis (denoted $\Pi^p_{\mathrm{c},\mathrm{f}}$ and $\Pi^A_{\mathrm{c},\mathrm{f}}$) with $H=16$ and $H_{\mathrm c}=4$ to match each channel's temporal structure. For pace (\mbox{$m=1$}), Haar wavelets~\citep{mallat1989wavelet} project onto piecewise-constant four-step block means, matching the plateau-like profiles in Eq.~\eqref{eq:pace_alloc} while isolating abrupt pace switches in the fine band. For actions (\mbox{$m=d_a$}), however, smooth constant-velocity transit forms locally linear ramps that would leak staircase residuals into the fine subspace under a piecewise-constant Haar basis. We therefore use order-two Alpert multiwavelets~\citep{alpert1993bases}, whose scaling subspace spans piecewise-linear functions on each eight-step half of the chunk (steps 0--7 and 8--15) without periodic boundary artifacts: linear motion progression stays strictly within $\Pi^A_{\mathrm c}$, leaving $\Pi^A_{\mathrm f}$ to capture only local curvature and fine waypoint adjustments around interaction transitions.
To suppress noise in coarse trends while preserving step-level detail, coarse features are extracted via $\Pi_{\mathrm c}(\bar{\mathbf X}_0)$ from the detached one-step clean estimate $\bar{\mathbf X}_0=[\mathbf A_s-\sigma_A(s)\,\mathbf u^A_{\mathrm{base}},\ \mathbf p_s-\sigma_p(s)\,\mathbf u^p_{\mathrm{base}}]$, whereas fine features are extracted via $\Pi_{\mathrm f}(\mathbf X_s)$ from the noisy chunk.

\noindent\textbf{How pace shapes the two action bands.}
The two channels are coupled through the action targets. Because $a_k$ is the demonstration interpolated at the end of step $k$, each action advances by its pace times the local demonstration velocity $\mathbf v_k$ (displacement per $\Delta t$):
\begin{equation}
a_k-a_{k-1}\approx p_k\,\mathbf v_k.
\label{eq:increment}
\end{equation}
Since both coarse projections act on each block separately (block means for pace, one least-squares line per half for actions), Eq.~\eqref{eq:increment} has two consequences.
(i) \emph{Pace level sets the coarse band:} the slope of each coarse action line is approximately the mean pace over that half times $\mathbf v_k$, so uniform motion at a constant pace lies entirely in the coarse band.
(ii) \emph{Pace transitions set the fine band:} a pace switch makes the pace sequence jump and, by Eq.~\eqref{eq:increment}, makes the action sequence bend at the same step, so fine components arise only in the pace block and the action half that contain the switch.
Apart from curvature of the demonstrated path, the fine bands of both channels are thus concentrated around pace transitions. This motivates the pace features used below: block means describe the pace level, while their differences and deviations locate the transitions.

\noindent\textbf{Pace refinement.}
A single-hidden-layer pace head (width 128) fuses $\mathbf h_s$ with the coarse and fine pace features to predict velocity residuals $\mathbf r^p_{\mathrm c},\mathbf r^p_{\mathrm f}\in\mathbb R^{H}$, projected into $\mathbf r^p=\Pi^p_{\mathrm c}(\mathbf r^p_{\mathrm c})+\Pi^p_{\mathrm f}(\mathbf r^p_{\mathrm f})$.
This yields the refined clean-pace estimate
\begin{equation}
\hat{\mathbf p}_0=\mathbf p_s-\sigma_p(s)\,\big(\mathbf u^p_{\mathrm{base}}+\mathbf r^p\big),
\label{eq:refined_pace}
\end{equation}
which inherits the lower noise level $\sigma_p(s)\le\sigma_A(s)$ to guide action refinement.

\noindent\textbf{Pace-guided action refinement.}
From $\hat{\mathbf p}_0$ under stop-gradient, we extract per-step pace features $\mathbf z\in\mathbb R^{H\times d_z}$ comprising each step's four-step block mean (local pace level), differences with neighboring block means (pace transitions), and deviation from its block mean together with its magnitude.
Conditioned on $\mathbf z$ and $(\sigma_A(s),\sigma_p(s))$, a FiLM layer~\citep{perez2018film} modulates the action states (fused from $\mathbf h_s$ and coarse/fine action features) to predict residuals $\mathbf r^A_{\mathrm c},\mathbf r^A_{\mathrm f}\in\mathbb R^{H\times d_a}$, while a gating head produces per-step gates $\mathbf g_{\mathrm c},\mathbf g_{\mathrm f}\in(0,2)^{H}$:
\begin{equation}
\mathbf r^A=\Pi^A_{\mathrm c}\big(\mathbf g_{\mathrm c}\odot\mathbf r^A_{\mathrm c}\big)+\Pi^A_{\mathrm f}\big(\mathbf g_{\mathrm f}\odot\mathbf r^A_{\mathrm f}\big),
\label{eq:action_residual}
\end{equation}
where $\odot$ broadcasts across action dimensions.
Applying the gates before projection keeps both corrections strictly within orthogonal subspaces, preventing time-varying gates from leaking high frequencies into the coarse band.
Since $\Pi^A_{\mathrm c}$ and $\Pi^A_{\mathrm f}$ are complementary orthogonal projections,
\begin{equation}
\|\mathbf r^A\|^2=\big\|\Pi^A_{\mathrm c}(\mathbf g_{\mathrm c}\odot\mathbf r^A_{\mathrm c})\big\|^2+\big\|\Pi^A_{\mathrm f}(\mathbf g_{\mathrm f}\odot\mathbf r^A_{\mathrm f})\big\|^2,
\label{eq:orthogonal_energy}
\end{equation}
so the coarse and fine corrections cannot cancel each other, and each gate rescales only its own band.

\noindent\textbf{Joint velocity.}
The final chunk velocity is
\begin{equation}
\mathbf u_\theta=\mathbf u_{\mathrm{base}}+\big[\mathbf r^A,\ \mathbf r^p\big],
\label{eq:joint_velocity}
\end{equation}
trained with Eq.~\eqref{eq:fm_loss}.
All residual output layers are zero-initialized so training starts from the base velocity.

\subsection{Implementation Details}
\label{sec:method_impl}
\label{sec:method_execution}

We initialize the vision-language backbone and the action expert from $\pi_{0.5}$~\citep{intelligence2025pi05} and add the refinement branch described above.
The chunk length is $H=16$, with $H_{\mathrm c}=4$ coarse coefficients per channel.
The speed scaling factor is mapped to $(\alpha-1)/(\bar\alpha-1)\in\{0,1\}$ and embedded by a two-layer SiLU MLP, while the noise-level embedding uses a zero-initialized output layer so pretrained conditioning is unchanged at initialization.
Active action and pace channels are zero-padded to the input width of the pretrained action expert, orthonormal wavelet projections execute in FP32, and gradients are stopped through $\mathbf u_{\mathrm{base}}$ when computing the coarse features.
Each training batch mixes chunks from demonstrated and accelerated trajectories, flow time $s$ is drawn from $\mathrm{Beta}(1.5,1)$ rescaled to $[0.001,1]$, and $\mu$ ramps linearly from $0$ to $1$ after warmup.
All tasks train for 10{,}000--15{,}000 steps (batch size 512, peak LR $5\times10^{-5}$) on Hygon BW1000 DCUs, using ten Euler steps at inference.

\section{Experiments}
\label{sec:experiments}

We evaluate WeavePace, which predicts actions and their per-step pace jointly, conditioned on the speed scaling factor $\alpha$, and refines them with pace-guided multi-scale wavelet refinement. Unless stated otherwise, WeavePace is trained on demonstrated ($\alpha=1$) and accelerated ($\alpha=\bar\alpha$) trajectories with $\bar\alpha=2.5$ and evaluated with $\alpha=\bar\alpha$. Our simulation and real-world experiments address three questions.
\begin{enumerate}
    \item[$\mathcal{Q}$1:] Does WeavePace improve the success-efficiency trade-off across simulation benchmarks?
    \item[$\mathcal{Q}$2:] How does each component contribute to performance?
    \item[$\mathcal{Q}$3:] Can within-chunk adaptive pacing improve success rates and reduce execution time on real-world tasks? 
\end{enumerate}

\subsection{Overall performance in simulation ($\mathcal{Q}1$)}
\label{sec:exp_main}
\label{sec:exp_setup}

\noindent\textbf{LIBERO.}
We construct demonstrated and accelerated trajectories for all four LIBERO suites (40 tasks)~\citep{liu2023libero}. Interaction phases are the steps preceding gripper opening, gripper closing, and contact events, with $p_{\mathrm{prec}}=1$. Overall, our policy at $\alpha=\bar\alpha$ raises mean success to 98.2\% while reducing control steps by 26.7\% over $\pi_{0.5}$ (Table~\ref{tab:libero}). The largest margin appears on LIBERO-Long (96.2\% vs.~92.4\% for $\pi_{0.5}$ and 89.2\% for PaceVLA~\citep{jeon2026pacevla}), which implies that continuous within-chunk pacing accelerates transit without sacrificing contact precision. Switching the same WeavePace weights back to $\alpha{=}1$ preserves---and slightly improves upon---constant-pace $\pi_{0.5}$ performance (97.7\% vs.~96.9\% on LIBERO), indicating that joint multi-speed training and multiscale wavelet refinement regularize action generation without degrading demonstrated-speed execution; activating $\alpha{=}2.5$ then cuts LIBERO steps by 24.5\% on jointly successful pairs (23.8\% overall mean, and 30.0\% on LIBERO-Long) while raising mean success to 98.2\%.
\begin{table}[!h]
\centering
\caption{LIBERO suite success (\%) and mean steps. 
}
\label{tab:libero}
\footnotesize
\renewcommand{\arraystretch}{1.05}
\setlength{\tabcolsep}{2.5pt}
\begin{tabular*}{\columnwidth}{@{\extracolsep{\fill}}lrrrrrc@{}}
\toprule
\textbf{Method} & \textbf{Spat.} & \textbf{Obj.} & \textbf{Goal} & \textbf{Long} & \textbf{Mean} & \textbf{Steps}$\downarrow$ \\
\midrule
$^\dagger$GR00T N1.5~\citep{bjorck2025gr00t} & \multicolumn{3}{c}{97.8 (3-suite)} & 89.2 & 95.7 & $^\star$163 \\
PaceVLA~\cite{jeon2026pacevla} & \multicolumn{3}{c}{97.1 (3-suite)} & 89.2 & 95.1 &$^
\star$128 \\
$\pi_{0.5}$ baseline~\citep{intelligence2025pi05} & 98.8 & 98.2 & 98.0 & 92.4 & 96.9 & 156.0 \\
WeavePace ($\alpha{=}1$) & 99.0 & 99.2 & \textbf{98.2} & 94.4 & 97.7 & 150.1 \\
\textbf{WeavePace ($\alpha{=}2.5$)} & \textbf{99.4} & \textbf{99.6} & 97.8 & \textbf{96.2} & \textbf{98.2} & \textbf{114.4} \\
\bottomrule
\end{tabular*}

\vspace{3pt}
\parbox{\columnwidth}{
    \scriptsize
    $\dagger$: results reported in~\citep[Table~1]{jeon2026pacevla}. $^\star$steps estimated from its reported SR and TPR.
}
\end{table}

\begin{figure*}[t]
\centering
\includegraphics[width=\textwidth]{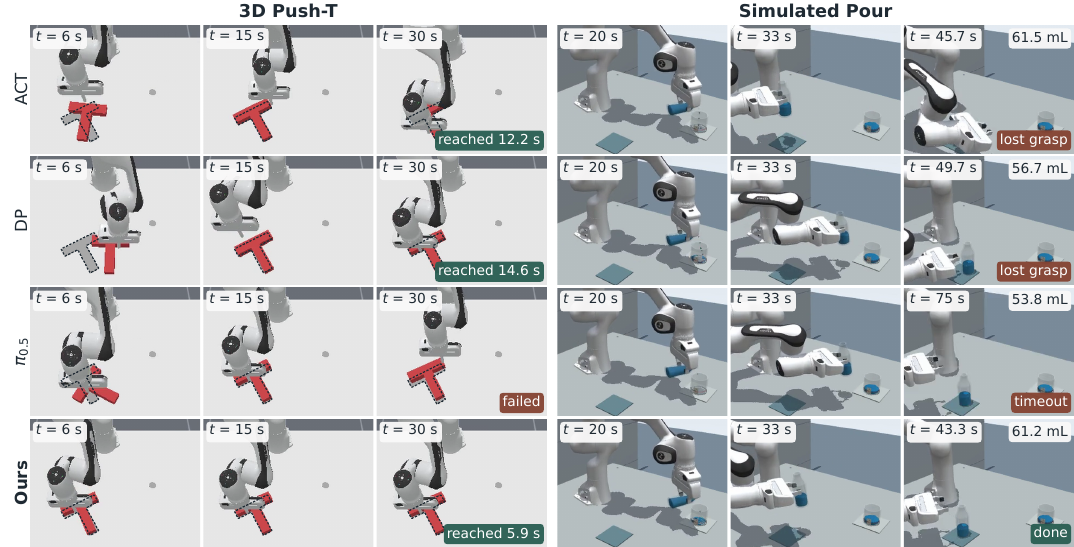}
\caption{Qualitative rollout comparison of ACT, Diffusion Policy (DP), $\pi_{0.5}$, and WeavePace ($\alpha{=}2.5$) from identical initial states at 20\,Hz. \textbf{Left (3D Push-T, overhead view):} dashed outlines mark the target T-pose; WeavePace accelerates the free-space approach and locks onto target coverage at $t{=}5.9$\,s (vs.~12.2\,s for ACT and 14.6\,s for DP, while $\pi_{0.5}$ fails to hold alignment). \textbf{Right (Simulated Pour, external view):} matched timestamps ($t{=}20$\,s, $33$\,s) and final frames; WeavePace completes the full pour-and-place sequence in 43.3\,s with 61.2\,mL delivered, whereas ACT and DP lose grasp during return and $\pi_{0.5}$ times out at 75\,s (53.8\,mL).}
\label{fig:sim_rollouts}
\end{figure*}

\noindent\textbf{Planar Push-T.}
On 10\,Hz planar RGB Push-T~\citep{florence2021ibc,chi2023diffusion}, interaction phases begin once goal coverage exceeds 0.60. The accelerated trajectories use $p_{\mathrm{prec}}=0.5$ in interaction phases, so that fine alignment is sampled twice as densely as in the demonstrations. We evaluate on 50 seeds (300 steps) by mean peak score $\max_t\min(1,\mathrm{coverage}/0.95)$. Unlike speed-only methods, our continuous pace representation allocates sub-step resolution ($p_k<1$) during fine alignment while accelerating approach, achieving 90.1 best-five mean and 92.0 best-single coverage---consistently surpassing diffusion, flow, and VLA baselines (Table~\ref{tab:pusht2d}).
\begin{table}[!h]
\centering
\caption{Planar Push-T coverage results.
}
\label{tab:pusht2d}
\footnotesize
\renewcommand{\arraystretch}{1.10}
\begin{tabular*}{\columnwidth}{@{\extracolsep{\fill}}lccc@{}}
\toprule
\textbf{Method} & \textbf{Best-five mean} & \textbf{Best single} & \textbf{$^\star$Steps $\downarrow$} \\
\midrule
$^\dagger$Flow Matching & 65.3 & 68.3 & -- \\
$^\dagger$DP-DDPM (100 steps)~\citep{chi2023diffusion} & 76.0 & 77.5 & -- \\
$^\dagger$Tube Diffusion Policy~\citep{xue2026tdp} & 82.0 & 85.6 & -- \\
$\pi_{0.5}$($p_{\mathrm{prec}}=0.5$) & 79.4 & 81.3 & 266.5 \\
\textbf{WeavePace (ours)} & \textbf{90.1} & \textbf{92.0} & \textbf{239.0} \\
\bottomrule
\end{tabular*}

\vspace{3pt}
\parbox{\columnwidth}{
    \scriptsize
    $\dagger$: results reported in~\citep[Table~II]{xue2026tdp}.
    $^\star$All-episode mean steps at best single.
}
\end{table}

\noindent\textbf{3D Push-T.}
We modify ManiSkill3~\citep{tao2025maniskill3} \texttt{PushT-v1} resets to place the arm away from the block, creating a free-space approach before contact. Policies observe two RGB views and joint states and output 20\,Hz joint targets (executing 5 steps per 16-step chunk); a closed-loop expert generates a demonstrated and an accelerated trajectory from each of 100 training states (Sec.~\ref{sec:method_formulation}). Interaction phases begin at first contact between the end effector and the block, with $\bar\alpha=2.5$ during approach and $p_{\mathrm{prec}}=1$ after contact. Evaluated across 20 held-out scenes $\times$ 3 seeds (600 steps, success at final coverage $\ge 0.90$), WeavePace reaches 51.7\% success---more than tripling $\pi_{0.5}$ (16.7\%) and outperforming ACT (30.0\%) and Diffusion Policy (21.7\%) in fewer steps (Table~\ref{tab:pusht3d}). Accelerating the approach shortens time-to-contact and preserves the remaining step budget at full demonstration resolution for fine block alignment (Fig.~\ref{fig:sim_rollouts}, left).

\begin{table}[!ht]
\centering
\caption{3D Push-T results (20 held-out scenes $\times$ 3 seeds, 600 steps).}
\label{tab:pusht3d}
\footnotesize
\renewcommand{\arraystretch}{1.10}
\setlength{\tabcolsep}{3pt}
\begin{tabular*}{\columnwidth}{@{\extracolsep{\fill}}lccc@{}}
\toprule
\textbf{Method} & \textbf{Success rate (\%)} & \textbf{Mean coverage} & \textbf{Mean steps $\downarrow$} \\
\midrule
Diffusion Policy~\citep{chi2023diffusion} & 21.7 & 0.58 & 510.7 \\
ACT~\citep{zhao2023act} & 30.0 & 0.63 & 443.0 \\
$\pi_{0.5}$ baseline~\citep{intelligence2025pi05} & 16.7 & 0.62 & 444.9 \\
\textbf{WeavePace (ours)} & \textbf{51.7} & \textbf{0.69} & \textbf{363.2} \\
\bottomrule
\end{tabular*}
\end{table}

\noindent\textbf{Simulated fluid pouring.}
We build a two-way coupled rigid-body and particle-fluid MuJoCo~\citep{todorov2012mujoco} task with a Franka Panda arm and ManiSkill2~\citep{gu2023maniskill2} \texttt{Pour-v0} assets (three RGB views, joint/gripper state, 20\,Hz control; 160 training and 20 validation scenes with varying poses and initial fills). A closed-loop expert generates a demonstrated ($\alpha=1$) and an accelerated ($\alpha=\bar\alpha$) trajectory for each training scene. Grasping, pouring, and placement are interaction phases ($p_{\mathrm{prec}}=1$). Strict success requires finishing within 75\,s, holding 0.5\,s, delivering $60\pm2$\,mL, and spilling $\le 3$\,mL.
Because fluid inertia tightly couples tilt timing to final volume, uniform-rate policies trade timeouts against dosing accuracy. By accelerating only transit while keeping full resolution during interaction phases  (Fig.~\ref{fig:framework}(b)), WeavePace achieves 80\% strict success and 1.49\,mL volume MAE with zero timeouts, outperforming ACT and Diffusion Policy in both accuracy and speed (Table~\ref{tab:pour}). In the synchronized rollout comparison (Fig.~\ref{fig:sim_rollouts}, right), WeavePace finishes cleanly at $43.3$\,s ($61.2$\,mL), whereas ACT and Diffusion Policy drop the bottle on return and $\pi_{0.5}$ times out at $75$\,s ($53.8$\,mL).

\subsection{Contributions of the pacing components ($\mathcal{Q}2$)}
\label{sec:exp_ablation}

\noindent\textbf{Joint prediction of action and pace.}
We compare three $\pi_{0.5}$ variants without $\alpha$-conditioning or pace prediction trained on demonstrated ($\alpha{=}1$), accelerated ($\alpha{=}\bar\alpha$), or both datasets (Table~\ref{tab:pour}). Demonstrated data alone frequently times out (30\% success, 8 timeouts), whereas combining both underperforms accelerated-only training because identical observations map to two speeds and induce mode averaging, yielding a mean episode length (987.4 steps) between the demonstrated-only (1158.5) and accelerated-only (884.9) variants. Adding $\alpha$-conditioning and joint pace prediction on the combined data (WeavePace w/o wavelet) resolves this ambiguity, raising success to 60\% while cutting timeouts and volume MAE.

\begin{figure}[!htb]
\centering
\includegraphics[width=0.78\columnwidth]{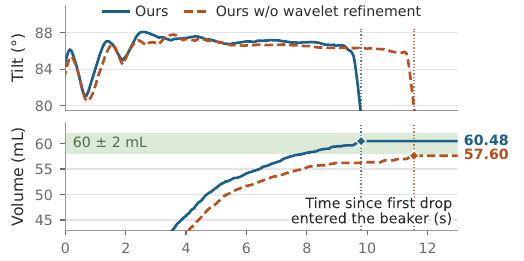}
\caption{Bottle tilt and beaker volume for paired simulated pours by WeavePace with and without wavelet refinement ($\alpha=\bar\alpha$; shaded: $60\pm2$\,mL target).}
\label{fig:pouring_accuracy}
\end{figure}

\noindent\textbf{Pace-guided multi-scale wavelet refinement.}
Adding the wavelet refinement branch lifts strict success from 60\% to 80\%, eliminates all timeouts, and reduces volume MAE below the 2\,mL tolerance (Table~\ref{tab:pour}). By refining the Haar-decomposed pace first and using its local level and transitions to separately gate coarse and fine Alpert action residuals, the policy couples phase changes directly to precise waypoint adjustments. In the paired rollout with $\alpha=\bar\alpha$ (Fig.~\ref{fig:pouring_accuracy}), the full model starts retracting the bottle as the beaker volume approaches 60\,mL, whereas the model without wavelet refinement tilts back later and misses the target band.

\begin{table}[!t]
\centering
\caption{Simulated fluid pouring results.}
\label{tab:pour}
\footnotesize
\setlength{\tabcolsep}{4pt}
\renewcommand{\arraystretch}{1.1}
\resizebox{\columnwidth}{!}{%
\begin{tabular}{@{}lcccc@{}}
\toprule
\textbf{Method} & \textbf{Success} & \textbf{Timeouts} & \textbf{Volume MAE} & \textbf{Mean steps} \\
\midrule
ACT~\citep{zhao2023act}
& 60 & 0 & 3.96 & 939.2 \\
Diffusion Policy~\citep{chi2023diffusion}
& 65 & 1 & 2.01 & 951.6 \\
\midrule
\cellcolor{gray!15}\textit{Ablation} & & & & \\
$\pi_{0.5}$ ($\alpha{=}1$ data)  
& 30 & 8 & 4.47 & 1158.5 \\
$\pi_{0.5}$ ($\alpha{=}\bar\alpha$ data)
& 50 & 2 & 2.33 & 884.9 \\
$\pi_{0.5}$ (both, w/o $\alpha$ \& pace)
& 45 & 6 & 3.87 & 987.4 \\
WeavePace w/o wavelet 
& 60 & 2 & 2.28 & 928.8 \\
\midrule
\textbf{WeavePace} (ours)
& \textbf{80} & 0 & \textbf{1.49} & 899.0 \\
\bottomrule
\end{tabular}%
}
\par\vspace{3pt}
\parbox{\columnwidth}{%
\raggedright
\scriptsize
\textit{Note:} Evaluated on 20 validation scenes (60\,mL target). Success is reported in \%, and volume MAE in mL. Timeouts are counted over all 20 scenes. 
}
\end{table}

\begin{figure}[!t]
\centering
\includegraphics[width=\columnwidth]{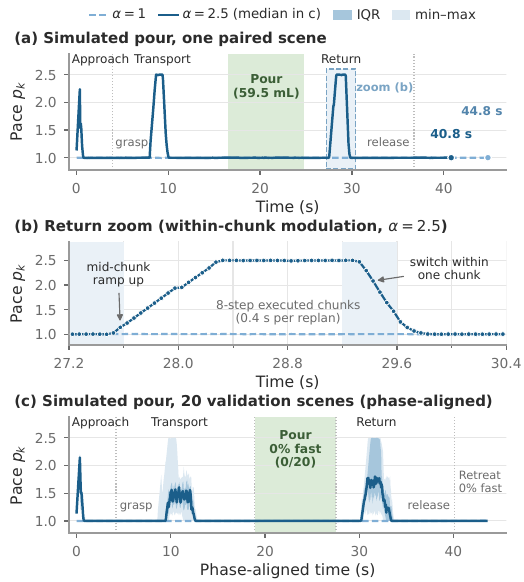}
\caption{Predicted pace $p_k$ over time on simulated fluid pouring (20\,Hz, 8 executed steps per 16-step chunk). (a) Paired rollout of one checkpoint under $\alpha{=}1$ (flat $p_k{\approx}1.0$, 44.8\,s) and $\alpha{=}2.5$ (accelerates transit while holding $p_k{=}1.0$ during grasping, pouring, and release, 40.8\,s). (b) Step-level zoom on Return showing continuous mid-chunk ramp-up and deceleration within individual 8-step chunks. (c) Phase-aligned pace across all 20 validation scenes (median, IQR, min--max), with 0\% accelerated steps during pouring and retreat.}
\label{fig:pace_curves}
\end{figure}

\noindent\textbf{Predicted pace over time and within-chunk modulation.}
\label{sec:exp_pace}
To inspect how the learned policy modulates timing in closed loop without explicit phase classifiers, Fig.~\ref{fig:pace_curves} analyzes the per-step pace $p_k$ predicted by a single WeavePace checkpoint across all 20 validation scenes of simulated pouring under both $\alpha{=}1$ and $\alpha{=}2.5$.
On a paired rollout from the same initial scene (Fig.~\ref{fig:pace_curves}(a)), conditioning on $\alpha{=}1$ holds the predicted pace flat at $p_k\in[0.997,1.004]$ throughout the 44.8\,s episode (59.52\,mL delivered, 0\,mL spill). Switching the same weights to $\alpha{=}2.5$ produces three distinct transit acceleration pulses---Approach (peak $2.24$), Transport (plateau $2.50$), and Return (plateau $2.50$)---while dropping strictly back to $p_k{=}1.00$ during Grasp, Pour, and Place/Release. Total execution time drops to 40.8\,s ($-80$ steps), while the pouring window itself remains identical ($8.25$\,s in both runs, 59.46\,mL delivered, 0\,mL spill).

Zooming into the Return phase at step resolution (Fig.~\ref{fig:pace_curves}(b)) directly illustrates within-chunk pacing: every executed 8-step replan window ($0.4$\,s) contains smooth per-step transitions, initiating acceleration mid-chunk ($27.2\text{--}27.6$\,s: $1.00\to1.14$), cruising at $\bar\alpha{=}2.5$, and switching from cruise back to braking within a single chunk ($29.2\text{--}29.6$\,s: $2.50\to1.47$) before landing cleanly on $1.00$ for placement. Across all 20 validation scenes, every episode (20/20) exhibits executed 8-step chunks mixing accelerated ($p_k{>}1.1$) and precision ($p_k{\le}1.1$) steps (median 9.5, range 4--15 mixed chunks per rollout).

Phase-aligning all 20 validation rollouts by the five task events (Fig.~\ref{fig:pace_curves}(c)) confirms that this behavior is highly consistent rather than scene-specific. Under $\alpha{=}1$, the policy stays at demonstrated speed across all scenes ($\max_k p_k{=}1.013$, mean 51.4\,s, 4 timeouts). Under $\alpha{=}2.5$, the same policy selectively accelerates only Approach (peak $2.19\text{--}2.24$, 17.2\% accelerated steps), Transport (peak $1.80\text{--}2.50$, 18.7\%), and Return (peak $1.81\text{--}2.50$, 21.9\%), while recording \textbf{0.0\% accelerated steps} during Pour (0/3{,}440 steps across all 20 scenes) and Retreat (0/1{,}345 steps), cutting mean episode duration to 43.5\,s ($-15.5\%$ steps) with zero timeouts.

\subsection{Real-world performance on long-horizon tasks ($\mathcal{Q}3$)}
\label{sec:exp_real}

\begin{figure}[tb]
\centering
\includegraphics[width=\columnwidth]{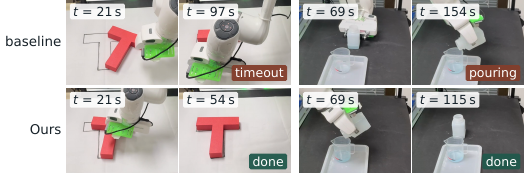}
\caption{Qualitative comparison on real-world Push-T (left) and Pour (right) between the $\pi_{0.5}$ baseline (top) and WeavePace (bottom). For each task, column~1 compares matched timestamps after motion onset ($t{=}21$\,s and $t{=}69$\,s) and column~2 shows the final recorded frames. WeavePace finishes Push-T in 54\,s and Pour in 115\,s, whereas $\pi_{0.5}$ times out on Push-T ($t{=}97$\,s) and is still pouring when recording ends at $t{=}154$\,s.}
\label{fig:hardware}
\end{figure}

We deploy WeavePace on a 7-DoF Franka Panda arm equipped with three RGB cameras at 30\,Hz control for real-world Push-T (block alignment and arm withdrawal) and Pour (bottle grasping, pouring to target fill, and placement, failing on underfill, spill, or timeout; Fig.~\ref{fig:hardware}). For each task, we collect 50 demonstrations by teleoperating the arm with GELLO~\citep{wu2024gello}. During offline data preparation, contact/alignment in Push-T and grasping/pouring/placement in Pour are labeled as interaction phases ($p_{\mathrm{prec}}=1$), with $\bar\alpha=2.5$ in transit and chunk horizon $H=16$. Commands execute directly at the robot's native 30\,Hz control rate without controller retuning, phase classifiers, or chunk-level routers. Trials are timed from motion onset to return, capping Push-T failures and Pour timeouts at 180\,s (other Pour failures use measured duration).

\begin{table}[!htb]
\centering
\caption{Real-world Push-T and Pour results (20 trials per method).}
\label{tab:real_world}
\footnotesize
\renewcommand{\arraystretch}{1.10}
\setlength{\tabcolsep}{4pt}
\begin{tabular*}{\columnwidth}{@{\extracolsep{\fill}}llccc@{}}
\toprule
\textbf{Task} & \textbf{Methods} & \textbf{Success(\%)} & \textbf{Successful trials (s)} & \textbf{All trials (s)} \\
\midrule
Push-T & $\pi_{0.5}$ & 20.0 & 102.9 & 164.6 \\
       & Ours & \textbf{70.0} & \textbf{55.9} & \textbf{93.1} \\
\cmidrule(r){2-5}
Pour   & $\pi_{0.5}$ & 80.0 & 118.7 & 122.0 \\
       & Ours & \textbf{95.0} & \textbf{99.5} & \textbf{104.8} \\
\bottomrule
\end{tabular*}
\end{table}

On both long-horizon tasks, within-chunk pacing substantially improves reliability and speed (Table~\ref{tab:real_world}). On Push-T, anchoring fine resolution at contact while accelerating free-space approach and withdrawal boosts success from 20.0\% to 70.0\% and nearly halves successful-trial duration (102.9\,s $\to$ 55.9\,s), whereas $\pi_{0.5}$ frequently exhausts the episode horizon before finishing alignment. On Pour, success rises from 80.0\% to 95.0\% while reducing successful-trial duration by 19.2\,s (118.7\,s $\to$ 99.5\,s). Figure~\ref{fig:hardware} shows a successful WeavePace trial and a failed baseline trial for each task at matched timestamps and terminal frames.

\subsection{Discussion: why can acceleration improve success?}
\label{sec:discussion}
Although faster execution might be expected to cost precision, WeavePace is both faster and more successful than constant-pace baselines on all tasks. Our results suggest three contributing mechanisms. First, acceleration is confined to transit (Sec.~\ref{sec:exp_pace}), so under a fixed horizon the time it saves is returned to interaction: the same pouring checkpoint times out in 4 of 20 scenes at $\alpha{=}1$ but in none at $\alpha{=}2.5$. Second, a chunk generated at $p_k{=}2.5$ spans up to 40 demonstration steps, so transit is crossed with fewer policy queries and chunk boundaries at which errors can compound~\citep{zhao2023act,shi2023awe}; consistently, the same weights gain the most on LIBERO-Long (94.4\% $\to$ 96.2\%). Third, conditioning on $\alpha$ separates the two timings of each demonstration instead of averaging them (Sec.~\ref{sec:exp_ablation}).

\section{Conclusion and Limitations}
\label{sec:conclusion}
We presented WeavePace, a VLA policy that moves beyond constant pace chunking by jointly predicting actions and stepwise pace under a speed scaling factor. Its multiscale wavelet refinement branch updates pace first and uses its local trends and transitions to guide coarse and fine action corrections, enabling rapid transit and precise interaction. Across four simulation domains and two real-world tasks, within-chunk adaptive pace improved both task success and execution efficiency over constant-pace policies.

\noindent\textbf{Limitations and future work.}
First, offline trajectory retiming relies on task-specific phase rules (e.g., gripper events, contact, or block coverage) to construct training targets; discovering interaction phases automatically from force/contact feedback or policy uncertainty would remove this offline supervision. Second, we condition on a binary speed scaling factor $\alpha\in\{1,\bar\alpha\}$ with a prescribed acceleration ceiling $\bar\alpha$, rather than continuously varying speed budgets or dynamics-aware velocity limits. Finally, while our formulation supports both acceleration ($p_k>1$) and sub-step refinement ($p_k<1$, validated on Planar Push-T), extending deceleration to cross-embodiment egocentric human demonstrations remains an important direction for future work. We hope this work motivates treating execution timing as part of what a robot policy learns, enabling robots to move quickly where they can and carefully where they must.

\clearpage
\hypersetup{pdfborder={0 0 0}}
\bibliographystyle{plainnat}
\bibliography{references}
\end{document}